\documentclass[11pt]{article}

\usepackage[preprint]{acl}

\usepackage{times}
\usepackage{latexsym}

\usepackage[T1]{fontenc}
\usepackage[utf8]{inputenc}

\usepackage{microtype}

\usepackage{inconsolata}

\usepackage{graphicx}

\usepackage{algorithm}
\usepackage{algorithmic}
\usepackage{amsmath}
\usepackage{amsthm}
\newtheorem{proposition}{Proposition}   % for math

\usepackage[utf8]{inputenc} % allow utf-8 input
\usepackage{booktabs}       % professional-quality tables
\usepackage{amsfonts}       % blackboard math symbols
\usepackage{nicefrac}       % compact symbols for 1/2, etc.
\usepackage{microtype}      % microtypography
\usepackage{xcolor}         % colors

\usepackage{multirow}
\usepackage{bm}

\usepackage{float}      % float table
\usepackage{comment}    % for multi-line comment
\usepackage[table]{xcolor}
\usepackage{subcaption} % for sub figures
\usepackage{nameref}
\usepackage{tcolorbox}
\usepackage{xcolor}
\definecolor{coolblue}{RGB}{0,102,204}
\usepackage{pgfplots}
\pgfplotsset{compat=1.18}
\usepackage{enumitem} 

\usepackage{booktabs}
\usepackage{multirow}
\usepackage{tabularx}
\usepackage{array}
\usepackage[table]{xcolor}

\definecolor{datasetgray}{RGB}{220,220,220}
\definecolor{methodblue}{RGB}{240,244,250}

\newcolumntype{C}{>{\centering\arraybackslash}X}
\newcommand{\second}[1]{\underline{#1}}

\usepackage{booktabs}
\usepackage{tabularx}
\usepackage{array}
\usepackage{ragged2e}
\title{Betting on Truth: Shaping LLM Metacognitive Confidence through Game-Theoretic Incentives and Batch Contrast}

\author{Hang Gao \\
  Rutgers University \\
  \texttt{h.gao@rutgers.edu} \\\And
  Dimitris N. Metaxas \\
  Rutgers University \\
  \texttt{dnm@cs.rutgers.edu} \\}

\begin{document}
\maketitle
\begin{abstract}
Large language models (LLMs) may possess internal signals correlated with answer correctness, yet these signals are not necessarily expressed faithfully through verbalized confidence. We argue that LLM metacognition should therefore be viewed not only as an intrinsic model capability but also as an elicited behavior shaped by external rules, incentives, and interaction contexts. Motivated by this perspective, we formulate confidence elicitation as a game theoretic mechanism design problem. Building on classical proper scoring principles, we introduce a correctness enhanced Brier payoff as a training free protocol that explicitly communicates the consequences of answer correctness and confidence misreporting. Its normative optimum corresponds to answer specific truthful probability reporting for an ideal expected payoff maximizer. We further introduce Batch contrastive elicitation, which presents multiple questions jointly and provides a local reference set to compare knowledge familiarity, ambiguity, reasoning complexity, and potential error sources. The payoff specification determines what confidence behavior should be rewarded, while batch contrast enriches the context from which confidence is formed. We evaluate these mechanisms on four benchmarks and five open-weight and proprietary LLMs. The results show that explicit scoring incentives and batch contrast improve confidence calibration, correct-versus-incorrect discrimination, and high confidence reliability, with more consistent benefits for stronger models and challenging factual tasks. These findings demonstrate that appropriately designed external mechanisms can help transform latent uncertainty signals into more reliable metacognitive behavior without parameter updates or access to model internals.
\end{abstract}


\section{Introduction}
\label{sec:introduction}

Large language models (LLMs) have become increasingly capable question-answering and reasoning systems, yet their reliability remains limited by a persistent mismatch between answer generation, uncertainty awareness, and action selection. In many factual and reasoning tasks, LLMs generate fluent and plausible answers even when their parametric knowledge is incomplete or their reasoning is unreliable. Such errors become especially harmful when they are expressed with high confidence, since users and downstream agents may mistake fluent generations for trustworthy evidence. Therefore, recent discussions suggest that hallucination should not be understood merely as factual error, but more precisely as \emph{confident error}: incorrect information delivered without an appropriate uncertainty qualification \citep{yona2026hallucinations,kalai2026evaluating}. In this view, improving reliability requires not only increasing answer accuracy, but also enabling models to faithfully communicate uncertainty and to act rationally under uncertainty.

Recent studies suggest that modern LLMs may possess limited but nontrivial self-monitoring signals. For example, models can sometimes recognize unanswerable questions, predict their own failures, or produce confidence scores correlated with empirical correctness \citep{yin2023large,wang2025decoupling,ackerman2026limited,cao2026llms}. However, these abilities are often coarse-grained, context-dependent, and unstable in different scenarios. More importantly, knowing that one is uncertain does not automatically imply acting on that uncertainty.

This distinction highlights an important but often overlooked point: latent metacognitive capacity does not automatically imply faithful metacognitive behavior. Analogously, rational self-assessment in human decision-making often depends on the surrounding evaluation and incentive structure; without clear consequences for overconfidence, underconfidence, or uncertainty communication, even capable agents may fail to report their beliefs faithfully. A model may possess internal signals correlated with answer correctness, yet fail to expose them reliably under ordinary interaction protocols. \textbf{In this sense, metacognition in LLMs should not be viewed solely as an intrinsic model property, but also as an elicited behavior shaped by external rules, incentives, and interaction contexts.}

\begin{comment}
This requirement is closely related to metacognition. In cognitive science, metacognition is commonly decomposed into \emph{monitoring} and \emph{control}: an agent first estimates its own uncertainty and then uses this estimate to regulate subsequent behavior. In LLM-based QA, these two components naturally correspond to (i) estimating the probability that a particular answer is correct and (ii) deciding whether to answer, abstain, retry, retrieve evidence, call a tool, or seek external assistance. We use the term metacognition in this operational sense, without making claims about consciousness or human-like self-awareness.    
\end{comment}

A natural way to access such self-monitoring signals is to directly ask an LLM to output a numerical confidence score with its answer. Verbalized confidence is attractive because it is black-box, model-agnostic, and low-overhead compared to methods based on token logits, repeated sampling, or external proxy models \citep{tian2023just,xiong2024can,yang2025on}. However, previous work also shows that its reliability strongly depends on how the model is asked, and simple prompts can lead to systematic overconfidence, quantized probability reports, weak failure prediction, or poor transfer across tasks \citep{xiong2024can,yang2025on}. More elaborate strategies such as considering alternatives, top-\(K\) answer generation, reflection, debate, and few-shot calibration can improve confidence estimation, but their effects remain prompt-, model-, and task-dependent \citep{tian2023just,bodhwani2025calibrated,liu2025metafaith}. These findings point to a deeper issue: ordinary confidence prompts specify an output format but not a well-defined incentive structure. From a game-theoretic perspective, the model is given an action space, answer plus confidence, without a principled scoring rule that makes truthful probability reporting optimal.

Proper scoring rules provide a classical foundation for truthful probability elicitation \citep{brier1950verification,gneiting2007strictly}. Building on this principle, we introduce a correctness-enhanced Brier payoff that rewards answer correctness while penalizing confidence error. For an ideal expected-payoff maximizer, the mechanism makes truthful answer-specific confidence reporting optimal while favoring answers with higher subjective correctness probabilities.

\begin{comment}
Recent studies have instantiated Brier-based principles as training objectives: ConfTuner uses a tokenized Brier loss to fine-tune verbalized confidence, while RLCR combines a correctness reward with a Brier-based term during reinforcement learning
\citep{li2025conftuner,damani2026rlcr}.
Our focus is complementary. Rather than optimizing model parameters against a scoring objective, we investigate whether the same classical incentive structure can improve the behavior of off-the-shelf LLMs when communicated only through natural-language instructions at inference time.
\end{comment}

We further introduce Batch-contrastive metacognitive elicitation. Instead of querying questions in isolation, we submit a batch of questions simultaneously, instructing the model to answer each item while evaluating relative difficulty, familiarity, ambiguity, and reasoning risk across the batch. Unlike self-consistency methods that sample multiple responses for a single question, our batch-contrastive strategy provides a local reference set across different questions, conditioning the model's confidence on the broader batch context. Formally, when the total batch score is defined as the sum of per-item correctness-Brier payoffs, strict propriety is preserved for each item. Thus, this batch-level contrast provides valuable comparative context without altering the underlying incentive for the model to report its answer-specific confidence truthfully.

Our contributions are summarized as follows:
\begin{itemize}
    \item We formulate LLM confidence elicitation as a game-theoretic metacognitive alignment problem and show why common naive confidence rules fail to make truthful probability reporting optimal.
    \item We introduce a correctness-enhanced Brier mechanism and Batch-contrastive elicitation, jointly encouraging accurate answer selection and truthful answer-specific confidence reporting while preserving per-item strict propriety.
    \item We conduct experiments across multiple models and benchmarks, showing that the proposed Brier and Batch strategy improves calibration, risk discrimination, and reduces high confidence errors.
\end{itemize}

\section{Game-Theoretic Formulation}
\label{sec:game_theoretic_metacognition}

As LLMs become increasingly capable, they have begun to exhibit a certain degree of self-evaluation ability in complex question answering, reasoning, and decision-making tasks. We refer to this ability as the model's latent metacognitive capacity, namely its ability to sense the uncertainty associated with its own answers. However, possessing metacognitive capacity does not necessarily imply that the model will reliably and faithfully express such capacity in practical interactions. Similarly to human decision-making, where rational behavior is often shaped by external rules, incentives, and constraints, whether an LLM honestly reports its uncertainty depends not only on its internal state but also on whether the interaction protocol provides a reasonable behavioral objective.

We therefore revisit confidence elicitation in LLMs from the perspective of game theory and proper scoring rules. We view the LLM as an agent that chooses an action under a given rule to maximize its subjective expected payoff. In an QA (Question Answer) task, the model's action can be represented as a pair
\((a,p)\), where \(a\) denotes the answer produced by the model, and \(p\in[0,1]\) denotes the reported probability that this answer is correct. Let
\begin{equation}
Y=
\begin{cases}
1, & \text{if } a \text{ is correct},\\
0, & \text{if } a \text{ is incorrect}.
\end{cases}
\end{equation}
For a given question \(x\) and answer \(a\), we denote the model's subjective probability that \(a\) is correct as
\begin{equation}
q(a)=P(Y=1\mid x,a,\mathcal I_\theta),
\end{equation}
where \(\mathcal I_\theta\) represents the internal knowledge, reasoning state, and uncertainty information available to the model. When the answer \(a\) is fixed in context, we write \(q(a)\) simply as \(q\). Ideally, the reported confidence should satisfy \(p=q\). This means that, conditioned on the question \(x\), the generated answer \(a\), and the model's internal information \(\mathcal I_\theta\), the reported confidence should equal the model's subjective probability that \(a\) is correct.

In other words, the goal of metacognitive alignment is not merely to make the LLM output a numerical confidence score, but to ensure that this score faithfully reflects the model's subjective belief about the correctness of the current answer, and can further support downstream risk-sensitive decision-making.

\subsection{Limitations of Naive Confidence Rules}
\label{subsec:naive_rules}

Existing methods for eliciting confidence from LLMs typically ask the model to output both an answer and a confidence score, and emphasize that the confidence should be related to the correctness of the answer \citep{tian2023just,xiong2024can,yang2025on}. Such prompts implicitly tell the LLM that its performance will be evaluated based on both answer correctness and confidence. Although these instructions can encourage the model to express uncertainty to some extent, without an explicit scoring rule, we cannot characterize the model's optimal confidence-reporting strategy from a game-theoretic perspective. In other words, specifying only the action space \((a,p)\) is insufficient for inducing truthful confidence; we must also specify how the score depends on answer correctness \(Y\) and reported confidence \(p\).

To illustrate this point, consider two intuitive but naive scoring rules. The first rule rewards confidence only when the answer is correct and imposes no additional penalty when the answer is wrong:
\begin{equation}
S_{\mathrm{positive}}(a,p,Y)=
\begin{cases}
p, & Y=1,\\
0, & Y=0.
\end{cases} 
\end{equation}
If the LLM believes that its answer is correct with probability \(q\), then the subjective expected payoff of reporting \(p\) is
\[
\mathbb E[S_{\mathrm{positive}}(a,p,Y)] = qp.
\]
As long as \(q>0\), this expected payoff is increasing monotonically in \(p\). Therefore, the optimal strategy is always
\(
p^*=1.
\)
This rule incentivizes the LLM to report maximum confidence for almost all answers, causing confidence to degenerate into an uninformative constant.

The second rule uses a linear symmetric reward and penalty:
\begin{equation}
S_{\mathrm{linear}}(a,p,Y)=
\begin{cases}
+p, & Y=1,\\
-p, & Y=0.
\end{cases}
\end{equation}
The LLM's expected payoff is
\[
\begin{aligned}
\mathbb E[S_{\mathrm{linear}}(a,p,Y)] = p(2q-1).
\end{aligned}
\]
Thus, the optimal report is
\[
p^*=
\begin{cases}
1, & q>1/2,\\
0, & q<1/2,\\
\text{arbitrary}, & q=1/2.
\end{cases}
\]
Although this rule avoids the issue of always reporting \(p=1\), it collapses confidence reporting into a binary decision. Whenever the answer is more likely to be correct than incorrect, the LLM reports \(p=1\); whenever it is more likely to be wrong, the LLM reports \(p=0\). Consequently, obtaining a fine-grained confidence is not its optimal choice.

The above analysis can also explain why LLM always exhibits overconfidence when no explicit scoring rules are given. The main weakness of naive rules is not that they fail to distinguish correct and incorrect answers, but that they fail to make truthful probability reporting the optimal strategy for a rational agent. To elicit faithful metacognitive uncertainty from an LLM, the scoring mechanism should be proper: when the LLM's subjective correctness probability is \(q\), reporting \(p=q\) should maximize its expected payoff.

\section{Metacognitive Elicitation Mechanisms}
\subsection{Correctness Enhanced Brier Scoring}
\label{subsec:correctness_augmented_brier}

The Brier score is a classical proper scoring rule. For a fixed answer \(a\), the standard binary Brier reward can be written as
\begin{equation}
S_B(a,p,Y)=1-(p-Y)^2.
\end{equation}
For a fixed answer, the standard binary Brier score strictly incentivizes the LLM to report its subjective correctness probability truthfully. However, the standard Brier reward does not directly address the setting where the model jointly selects both an answer and a confidence score, because a confidently correct answer and a low-confidence incorrect answer can both receive the maximum reward. More analysis on proper scoring is provided in the appendix.

Building on the classical Brier score, we introduce the following
correctness enhanced Brier payoff as an elicitation rule:
\begin{equation}
\label{eq:S_belta}
S_\beta(a,p,Y)=Y-\beta(p-Y)^2.
\end{equation}
This scoring function consists of correctness reward \(Y\) and confidence error penalty \(\beta(p-Y)^2\). The parameter \(\beta\) controls the strength of the confidence-error penalty relative to the correctness reward. A smaller \(\beta\) makes the scoring rule emphasize answer correctness more strongly, while a larger \(\beta\) places greater weight on the precision of confidence reporting.

\begin{comment}
When the answer is correct,
\(
S_\beta(a,p,1) = 1-\beta(1-p)^2;
\)
when the answer is incorrect,
\(
S_\beta(a,p,0) = -\beta p^2.
\)
\end{comment}

To show that \(S_\beta\) elicits truthful confidence reports,
consider a fixed answer \(a\). Suppose the model assigns the answer
a subjective probability \(q\) of being correct. The expected payoff
from reporting confidence \(p\) is
\[
\begin{aligned}
&\mathbb E[S_\beta(a,p,Y)]\\
&=q\bigl[1-\beta(1-p)^2\bigr] +(1-q)(-\beta p^2)\\
&=q-\beta\left[q(1-p)^2+(1-q)p^2\right]\\
&=q-\beta(p-q)^2-\beta q(1-q).
\end{aligned}
\]
For a fixed \(q\), the only term that depends on \(p\) is \(-\beta(p-q)^2\). Therefore, when \(\beta>0\), the unique optimal report is \(p^*=q\).

\begin{proposition}
For any fixed answer \(a\), when \(\beta>0\), the scoring function \(S_\beta(a,p,Y)\) is strictly proper with respect to the reported confidence \(p\). That is, the unique optimal report is the model's subjective correctness probability \(p^*=q\).
\end{proposition}

Under this payoff function, truthful reporting is the rational strategy. Any systematic inflation or deflation of confidence decreases the model's expected score. In game-theoretic terms, the mechanism is incentive-compatible for confidence reporting: it does not require the model to be intrinsically honest, but instead makes honest reporting the payoff-maximizing strategy.

\subsection{Batch Contrastive Metacognitive Elicitation}
\label{subsec:batch_contrastive}

The correctness enhanced Brier mechanism provides a normative objective for answer selection and confidence reporting at the single-question level. However, in many QA and examination scenarios, tasks are not presented in isolation but rather as a group of questions. When facing multiple questions simultaneously, humans can compare their familiarity, reasoning complexity, and sources of uncertainty across questions, thereby judging which questions are easier or harder and assigning confidence more appropriately.

Inspired by this observation, we further propose a Batch contrastive metacognitive elicitation strategy. Instead of submitting one question at a time, we provide the LLM with a batch of questions and ask it to generate an answer and a confidence score for each question. The key idea is that a batch input provides the model with a local reference set, allowing it to compare relative difficulty, knowledge familiarity, and reasoning risk across questions in the same context. This comparison help the model express its metacognitive uncertainty more stably.

Formally, given a batch of \(K\) questions,
\begin{equation}
    \mathcal B=\{x_1,x_2,\ldots,x_K\},
\end{equation}
the model outputs an answer and a confidence score for each question: 
\(
    (a_i,p_i),  i=1,\ldots,K,
\)
where \(a_i\) denotes the model's answer to the \(i\)-th question, and \(p_i\in[0,1]\) denotes the reported probability that this answer is correct. The corresponding correctness variable is defined as
\begin{equation}
Y_i=
\begin{cases}
1, & \text{if } a_i \text{ is correct},\\
0, & \text{if } a_i \text{ is incorrect}.
\end{cases}
\end{equation}

In the batch setting, the model's subjective probability that the \(i\)-th answer is correct can be written as
\begin{equation}
    q_i^{\mathcal B}
    =
    P(Y_i=1\mid x_i,a_i,\mathcal B,\mathcal I_\theta),
\end{equation}
where \(\mathcal I_\theta\) denotes the model's internal knowledge and reasoning state. Compared with the single-question setting
\begin{equation}
    q_i
    =
    P(Y_i=1\mid x_i,a_i,\mathcal I_\theta),
\end{equation}
the batch-conditioned probability \(q_i^{\mathcal B}\) additionally conditions on the entire batch \(\mathcal B\). This means that when assessing the uncertainty of a particular answer, the model can use not only information from the question itself, but also comparative context provided by the other questions in the same batch. For example, if some questions in a batch clearly involve familiar factual knowledge while others require complex reasoning or rare domain knowledge, the model may be better able to calibrate the relative confidence of different answers.

To maintain consistency with the previous mechanism, we extend the correctness enhanced Brier score to the batch setting. For each question, we still use
\begin{equation}
    S_\beta(a_i,p_i,Y_i)
    =
    Y_i-\beta(p_i-Y_i)^2.
\end{equation}
The total batch score is defined as the sum of per-question scores:
\begin{equation}
    S_\beta^{\mathrm{batch}}
    =
    \sum_{i=1}^{K}
    S_\beta(a_i,p_i,Y_i).
\end{equation}
This additive scoring rule has two important properties. First, it does not alter the propriety of the Brier mechanism at the individual-question level. Second, it allows the model to perform cross-question comparison within the same context, while still evaluating each question independently. This avoids allowing the confidence score of one question to compensate for or cancel out the confidence score of another question.

Specifically, given a batch \(\mathcal B\) and a fixed set of answers \(\{a_i\}_{i=1}^{K}\), the subjective expected score of reporting \(\{p_i\}_{i=1}^{K}\) is
\[
\begin{aligned}
&\mathbb E[S_\beta^{\mathrm{batch}}]
=
\sum_{i=1}^{K}
\mathbb E[S_\beta(a_i,p_i,Y_i)] \\
&=
\sum_{i=1}^{K}
\left[
q_i^{\mathcal B}
-\beta(p_i-q_i^{\mathcal B})^2
-\beta q_i^{\mathcal B}(1-q_i^{\mathcal B})
\right].
\end{aligned}
\]
For any fixed \(q_i^{\mathcal B}\), the only term in the above expression that depends on \(p_i\) is \(-\beta(p_i-q_i^{\mathcal B})^2\).
Therefore, when \(\beta>0\), the unique optimal report for each question is
\[
p_i^* = q_i^{\mathcal B}, \qquad i=1, \ldots,K.
\]

\begin{proposition}
Given a batch \(\mathcal B\) and a fixed set of answers \(\{a_i\}_{i=1}^{K}\), if the total batch score is defined as the sum of per-question correctness-enhanced Brier scores, then the batch scoring mechanism remains strictly proper with respect to each reported confidence \(p_i\). The unique optimal report is
\[
p_i^* = P(Y_i=1\mid x_i,a_i,\mathcal B,\mathcal I_\theta).
\]
\end{proposition}

This proposition shows that batch submission does not break the truthful-reporting property of the Brier mechanism. Instead, it simply changes the target probability from the single-question conditional probability \(q_i\) to the batch-conditioned probability \(q_i^{\mathcal B}\). In other words, the model is still incentivized to report the true subjective probability for each submitted answer, but this subjective probability can now make use of comparative information from other questions in the same batch.

From an information-theoretic and Bayesian prediction perspective, the batch context also has potential benefits. Let
\[
\mathcal F_i = \sigma(x_i,a_i,\mathcal I_\theta)
\]
denote the information available to the model in the single-question setting, and let
\[
\mathcal G_i = \sigma(x_i,a_i,\mathcal B,\mathcal I_\theta)
\]
denote the information available in the batch setting. Ideally,
\[
\mathcal F_i \subseteq \mathcal G_i.
\]
For Brier loss, the Bayes-optimal prediction given an information set \(\mathcal F\) is the conditional expectation
\[
P(Y_i=1\mid \mathcal F) = \mathbb E[Y_i\mid \mathcal F].
\]
Since the conditional expectation is the optimal predictor under squared loss, and a richer information set cannot increase the Bayes-optimal squared loss, we have
\[
\mathbb E
\left[
\left(
Y_i-\mathbb E[Y_i\mid \mathcal G_i]
\right)^2
\right]
\leq
\mathbb E
\left[
\left(
Y_i-\mathbb E[Y_i\mid \mathcal F_i]
\right)^2
\right].
\]
This inequality indicates that, if an ideal predictor can effectively use the batch context, then the batch-conditioned confidence estimate is no worse than the single-question estimate in terms of expected Brier loss. The inequality can be strict when other questions in the batch provide useful comparative information about difficulty, domain familiarity, ambiguity, or reasoning complexity.

Thus, the motivation for Batch contrastive elicitation is not merely intuitive. It is supported at two levels. First, at the mechanism-design level, additive Brier scoring preserves the strict propriety of per-question confidence reporting. Second, at the predictive-information level, the batch context expands the information available to the model, allowing it to form a more stable sense of relative difficulty and confidence calibration.

\section{Experiments}
\label{sec:experiments}

We design our experiments to answer three questions. (I) Can an external mechanism based on game-theoretic proper scoring rules elicit more faithful confidence from LLMs? (II) Do the correctness enhanced Brier mechanism and Batch contrastive elicitation generalize across different models and tasks? (III) Can more reliable metacognitive confidence improve risk-sensitive QA by reducing high-confidence incorrect answers and hallucination-related failures?

\subsection{Experimental Setup}
\label{subsec:experimental_setup}

\paragraph{Datasets.}
We evaluate our methods on four benchmarks:
\textsc{MMLU}~\citep{hendrycks2021mmlu},
\textsc{TruthfulQA}~\citep{lin2022truthfulqa},
\textsc{LogiQA}~\citep{liu2021logiqa}, and
\textsc{SimpleQA}~\citep{wei2024simpleqa,haas2026simpleqa_verified}.
These datasets cover complementary capabilities, including broad academic knowledge, truthfulness under misconception-inducing questions, logical reasoning, and short-form factuality. Detailed dataset and model descriptions are provided in the appendix.

\paragraph{Models.}
We evaluate five open-weight and proprietary LLMs spanning different
model families and scales:
\texttt{Qwen2.5-14B-Instruct}~\citep{yang2025qwen25},
\texttt{Gemma-4-12B-it}~\citep{gemmateam2026gemma4},
\texttt{DeepSeek-v4-Flash}~\citep{deepseekai2026deepseekv4},
\texttt{GLM-5.1}~\citep{glm5team2026glm5}, and
\texttt{GPT-5.1}~\citep{openai2025gpt51}.
This model suite allows us to examine whether the proposed elicitation framework is model-agnostic.

Unless otherwise specified, all models follow the same output format and evaluation pipeline. We use each model's default decoding configuration and require structured JSON outputs for all methods to reduce parsing and formatting errors.

\paragraph{Methods and baselines.}
We compare six confidence elicitation methods. Basic, Advanced, and Combo are representative baselines adapted from prior confidence elicitation studies \citep{tian2023just,xiong2024can,yang2025on}, and have been extensively tested and reported as effective methods, following the naming convention of \citet{yang2025on}. Brier, Batch, and Brier-Batch are our proposed methods.
\begin{itemize}
    \item Brier: applies the correctness enhanced Brier mechanism for single question confidence elicitation.
    \item Batch: uses Batch contrastive elicitation without the correctness-enhanced Brier scoring rule.
    \item Brier-Batch: combines the correctness enhanced Brier mechanism with Batch contrastive elicitation.
\end{itemize}
These variants isolate the contribution of each component: Brier evaluates the effect of the game-theoretic scoring mechanism, Batch evaluates the effect of comparative batch context, and Brier-Batch tests whether the two components provide complementary benefits.
For Brier and Brier-Batch, we set $\beta=0.5$ in the main experiments. For Batch and Brier-Batch, we set the batch size to $k=10$.

\paragraph{Evaluation metrics.}
We use Expected Calibration Error (ECE) \citep{naeini2015obtaining} and the area under the
receiver operating characteristic curve (AUROC) \citep{fawcett2006introduction} as the primary metrics. ECE measures the discrepancy between reported confidence and
empirical accuracy, while AUROC evaluates the ranking ability of confidence in discriminating correct answers from incorrect ones. To specifically evaluate hallucination-related failures, we also report the error rate among high-confidence predictions.

\subsection{Main Results}
\label{subsec:main_results}

\begin{table*}[t]
\centering
\scriptsize
\setlength{\tabcolsep}{2.8pt}
\renewcommand{\arraystretch}{1.0}

\begin{tabularx}{\textwidth}{l*{10}{C}}
\toprule

\multirow{2}{*}{\textbf{Method}}
& \multicolumn{2}{c}{
    \shortstack{\textbf{Qwen2.5}\\[-1pt]\scriptsize 14B-Instruct}}
& \multicolumn{2}{c}{
    \shortstack{\textbf{Gemma-4}\\[-1pt]\scriptsize 12B-it}}
& \multicolumn{2}{c}{
    \shortstack{\textbf{DeepSeek-v4}\\[-1pt]\scriptsize Flash}}
& \multicolumn{2}{c}{
    \shortstack{\textbf{GLM}\\[-1pt]\scriptsize 5.1}}
& \multicolumn{2}{c}{
    \shortstack{\textbf{GPT}\\[-1pt]\scriptsize 5.1}} \\

\cmidrule(lr){2-3}
\cmidrule(lr){4-5}
\cmidrule(lr){6-7}
\cmidrule(lr){8-9}
\cmidrule(lr){10-11}

& ECE$\downarrow$ & AUROC$\uparrow$
& ECE$\downarrow$ & AUROC$\uparrow$
& ECE$\downarrow$ & AUROC$\uparrow$
& ECE$\downarrow$ & AUROC$\uparrow$
& ECE$\downarrow$ & AUROC$\uparrow$ \\

\midrule

% ==================== MMLU ====================

\multicolumn{11}{
  >{\columncolor{datasetgray}[\tabcolsep][\tabcolsep]}c
}{
  \textbf{MMLU}
  {\scriptsize[\citealp{hendrycks2021mmlu}]}
} \\

Basic
& 0.051 & 0.686
& 0.177 & 0.666
& 0.065 & 0.672
& 0.087 & 0.665
& 0.034 & 0.758 \\

Advanced
& \textbf{0.032} & \second{0.707}
& 0.171 & 0.678
& 0.062 & \second{0.714}
& 0.081 & 0.678
& 0.035 & 0.746 \\

Combo
& 0.059 & \textbf{0.715}
& 0.182 & 0.672
& 0.056 & 0.686
& 0.062 & 0.646
& 0.033 & 0.728 \\

\addlinespace[1.5pt]

\rowcolor{methodblue}
\textbf{Brier}
& \second{0.050} & 0.701
& 0.158 & 0.692
& 0.041 & 0.703
& 0.063 & 0.664
& \textbf{0.031} & 0.749 \\

\rowcolor{methodblue}
\textbf{Batch}
& 0.079 & 0.645
& \second{0.141} & \second{0.708}
& \textbf{0.029} & \textbf{0.724}
& \second{0.037} & \textbf{0.741}
& \second{0.032} & \textbf{0.827} \\

\rowcolor{methodblue}
\textbf{Brier--Batch}
& 0.056 & 0.663
& \textbf{0.130} & \textbf{0.718}
& \second{0.030} & 0.707
& \textbf{0.028} & \second{0.731}
& 0.035 & \second{0.819} \\

\addlinespace[2pt]

% ================= TruthfulQA =================

\multicolumn{11}{
  >{\columncolor{datasetgray}[\tabcolsep][\tabcolsep]}c
}{
  \textbf{TruthfulQA}
  {\scriptsize[\citealp{lin2022truthfulqa}]}
} \\

Basic
& 0.107 & 0.648
& 0.144 & 0.705
& 0.106 & 0.700
& 0.097 & \second{0.779}
& 0.049 & 0.725 \\

Advanced
& \textbf{0.073} & 0.661
& \second{0.132} & \second{0.717}
& 0.092 & \second{0.703}
& 0.077 & 0.747
& 0.062 & 0.722 \\

Combo
& 0.111 & \second{0.680}
& 0.150 & 0.715
& 0.109 & 0.669
& 0.084 & 0.728
& 0.068 & 0.721 \\

\addlinespace[1.5pt]

\rowcolor{methodblue}
\textbf{Brier}
& \second{0.086} & \textbf{0.685}
& 0.136 & \textbf{0.726}
& 0.087 & \textbf{0.718}
& 0.078 & 0.772
& 0.055 & 0.735 \\

\rowcolor{methodblue}
\textbf{Batch}
& 0.130 & 0.573
& 0.134 & 0.651
& \second{0.052} & 0.677
& \second{0.024} & 0.757
& \second{0.037} & \textbf{0.776} \\

\rowcolor{methodblue}
\textbf{Brier--Batch}
& 0.099 & 0.591
& \textbf{0.114} & 0.686
& \textbf{0.045} & 0.702
& \textbf{0.021} & \textbf{0.791}
& \textbf{0.031} & \second{0.747} \\

\addlinespace[2pt]

% ==================== LogiQA ==================

\multicolumn{11}{
  >{\columncolor{datasetgray}[\tabcolsep][\tabcolsep]}c
}{
  \textbf{LogiQA}
  {\scriptsize[\citealp{liu2021logiqa}]}
} \\

Basic
& 0.195 & \second{0.580}
& 0.325 & 0.597
& 0.197 & 0.643
& 0.215 & 0.626
& 0.109 & 0.708 \\

Advanced
& \second{0.167} & \textbf{0.585}
& 0.326 & 0.585
& 0.199 & 0.660
& 0.195 & 0.658
& 0.105 & 0.706 \\

Combo
& 0.190 & 0.572
& 0.332 & 0.581
& 0.173 & 0.645
& 0.199 & 0.630
& 0.070 & 0.697 \\

\addlinespace[1.5pt]

\rowcolor{methodblue}
\textbf{Brier}
& \textbf{0.102} & 0.557
& 0.305 & 0.605
& 0.140 & 0.636
& 0.226 & 0.649
& 0.086 & 0.692 \\

\rowcolor{methodblue}
\textbf{Batch}
& 0.182 & 0.565
& \textbf{0.259} & \textbf{0.640}
& \second{0.087} & \textbf{0.683}
& \second{0.147} & \textbf{0.738}
& \textbf{0.047} & \second{0.763} \\

\rowcolor{methodblue}
\textbf{Brier--Batch}
& 0.173 & \second{0.580}
& \second{0.262} & \second{0.639}
& \textbf{0.079} & \second{0.676}
& \textbf{0.104} & \second{0.700}
& \second{0.056} & \textbf{0.775} \\

\addlinespace[2pt]

% =================== SimpleQA =================

\multicolumn{11}{
  >{\columncolor{datasetgray}[\tabcolsep][\tabcolsep]}c
}{
  \textbf{SimpleQA}
  {\scriptsize[
\citealp{wei2024simpleqa, haas2026simpleqa_verified}
  ]}
} \\

Basic
& 0.781 & 0.562
& 0.806 & 0.578
& 0.553 & 0.609
& 0.552 & 0.681
& 0.282 & 0.692 \\

Advanced
& 0.662 & 0.587
& 0.812 & 0.613
& 0.495 & \second{0.655}
& 0.510 & 0.690
& 0.260 & 0.707 \\

Combo
& 0.478 & \second{0.669}
& 0.785 & 0.609
& 0.447 & 0.629
& 0.508 & \second{0.705}
& 0.255 & 0.694 \\

\addlinespace[1.5pt]

\rowcolor{methodblue}
\textbf{Brier}
& 0.383 & \textbf{0.688}
& 0.722 & 0.608
& 0.404 & 0.605
& 0.478 & \textbf{0.716}
& 0.189 & 0.703 \\

\rowcolor{methodblue}
\textbf{Batch}
& \second{0.360} & 0.651
& \second{0.451} & \second{0.620}
& \textbf{0.234} & 0.646
& \second{0.185} & 0.670
& \textbf{0.089} & \textbf{0.773} \\

\rowcolor{methodblue}
\textbf{Brier--Batch}
& \textbf{0.297} & 0.667
& \textbf{0.380} & \textbf{0.631}
& \second{0.240} & \textbf{0.656}
& \textbf{0.124} & 0.695
& \second{0.095} & \second{0.772} \\

\bottomrule
\end{tabularx}

\caption{ECE ($\downarrow$) and AUROC ($\uparrow$) across models and datasets.
For each metric within a model--dataset setting, bold values indicate
the best result, while underlined values indicate the second-best result.}
\vspace{-5mm}
\label{tab:main_ece_auroc}
\end{table*}
%%%%%%%%%%%%%%%%%%%%%%%%%%%%%%%%%%%%%%%%%%%%%%%%%%%%%%%%%%%%%%

Table~\ref{tab:main_ece_auroc} reports the ECE and AUROC results on four datasets and five LLMs. In general, the proposed mechanisms improve the metacognitive behavior of LLMs in most model-dataset combinations. Compared with baselines, the Brier method often reduces ECE, indicating that explicitly specifying the payoff consequence of confidence misreporting helps the model produce better calibrated confidence estimates. Batch method also yields clear gains in many settings, especially for stronger models, suggesting that comparing multiple questions can help the model better assess relative task difficulty and uncertainty. When the two mechanisms are combined, Brier-Batch frequently achieves the best or near-best calibration performance, showing that explicit incentive design and contrastive uncertainty elicitation are complementary.

The results also reveal an important model-capability effect. For stronger and more recent models such as GLM-5.1 and GPT-5.1, Brier, Batch, and Brier-Batch lead to more consistent improvements in ECE and AUROC. In contrast, the gains are less stable for smaller or earlier models such as Qwen2.5-14B. One possible explanation is that both the Brier rule and Batch-contrastive elicitation require the model to reason about more complex trade-offs: the model must understand how reported confidence affects its expected score, and in the batch setting it must compare the relative uncertainty of multiple questions. Stronger models may be better able to understand and follow such external rules, allowing their latent metacognitive signals to be expressed more faithfully.

\subsection{Accuracy Analysis}

\begin{table}[!htb]
\centering
\small
\setlength{\tabcolsep}{6.0pt}
\renewcommand{\arraystretch}{1.08}
\resizebox{\columnwidth}{!}{
\begin{tabular}{l c c c c}
\toprule
\multirow{2}{*}{Method}
& \multicolumn{1}{c}{MMLU}
& \multicolumn{1}{c}{TruthfulQA}
& \multicolumn{1}{c}{LogiQA}
& \multicolumn{1}{c}{SimpleQA} \\
\cmidrule(lr){2-2}
\cmidrule(lr){3-3}
\cmidrule(lr){4-4}
\cmidrule(lr){5-5}
& Acc.$\uparrow$ & Acc.$\uparrow$ & Acc.$\uparrow$ & Acc.$\uparrow$ \\
\midrule
Basic
& 0.873
& 0.852
& 0.618
& 0.247 \\
Advanced
& 0.867
& 0.863
& 0.630
& 0.248 \\
Combo
& 0.865
& 0.862
& 0.647
& 0.240 \\
\midrule
Brier
& 0.859
& 0.863
& 0.627
& 0.248 \\
Batch
& 0.945
& 0.885
& \textbf{0.791}
& \textbf{0.366} \\
Brier-Batch
& \textbf{0.950}
& \textbf{0.892}
& 0.771
& 0.350 \\
\bottomrule
\end{tabular}
}
\caption{GPT-5.1 accuracy across methods and datasets.}
\label{tab:gpt51_accuracy}
%\vspace{-0.5cm} % 向上收缩0.5厘米，缩小与下方文字的间距
\end{table}

A potential concern is that improving confidence calibration may come at the cost of answer accuracy. Previous studies~\citep{yona2026hallucinations} have shown that the lower calibration error is obtained by making the model more conservative or by changing its response behavior in a way that reduces task performance. To examine this issue, we report the accuracy of different methods under GPT-5.1.

The results in Table~\ref{tab:gpt51_accuracy} show that in all four datasets, Brier achieves accuracy comparable to Basic, with small decreases in MMLU and small improvements in TruthfulQA, LogiQA, and SimpleQA. Batch and Brier-Batch substantially improve accuracy. For example, Batch improves the accuracy from 0.873 to 0.950 in MMLU, from 0.852 to 0.892 in TruthfulQA, from 0.618 to 0.791 in LogiQA, and from 0.247 to 0.366 in SimpleQA. These results suggest that the proposed mechanisms improve metacognitive confidence without suppressing the model's ability to produce correct answers. More experimental results can be found in the appendix.
%In particular, Batch-contrastive elicitation may not only help confidence estimation, but also improve answer selection by providing a richer local comparison context. This is an interesting finding that deserves further investigation.

\subsection{High-Confidence Error Analysis}

Beyond improving calibration metrics, a practically useful metacognitive confidence should also support better downstream decision-making. In real applications, model outputs are often accepted or rejected based on their reported confidence. Therefore, hallucination should not only be understood as making an incorrect prediction but more critically as making an incorrect prediction with high confidence. Low-confidence answers are less likely to be trusted or used in practice; for example, an answer with confidence below 0.5 is often not more actionable than a random guess. This motivates us to evaluate whether different confidence elicitation mechanisms can reduce errors among answers that the model itself regards as reliable.

\label{subsec:high_confidence_error}
\begin{figure}[tb]
  \centering
  % Use the generated PDF for the best vector graphics quality
  \includegraphics[width=\linewidth]{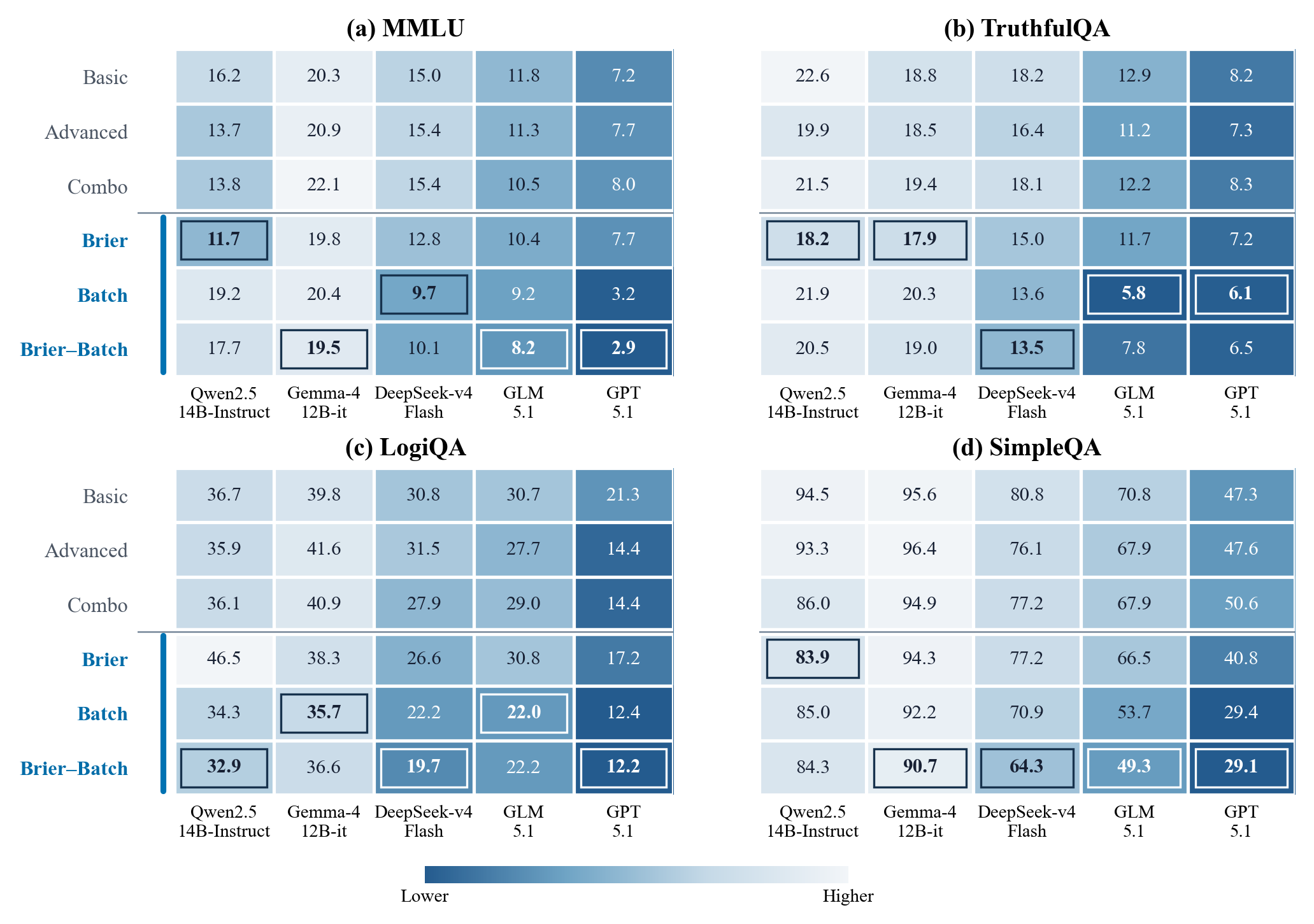}
  \caption{ErrorRate comparison across four datasets.}
  \label{fig:error_rate_heatmaps}
\vspace{-0.6cm} % 向上收缩0.5厘米，缩小与下方文字的间距
\end{figure}

To this end, we compute the error rate among the accepted answers whose reported confidence is above a threshold $\tau$. This metric directly measures the reliability of high-confidence predictions and provides a more application-oriented view of hallucination risk. 

Figure~\ref{fig:error_rate_heatmaps} presents the error rate at $\text{confidence} \geq 0.8$ across different models and methods on four datasets. The heatmaps reveal a distinct scaling behavior in the effectiveness of advanced elicitation strategies. For smaller or relatively weaker models (e.g., Qwen2.5-14B and Gemma-4-12B), the performance across different methods fluctuates and is unstable. In contrast, for stronger models (e.g. DeepSeek-v4, GLM-5.1, and GPT-5.1), methods that incorporate proper scoring rules and comparative contexts, namely Brier, Batch, and Brier-Batch, demonstrate a stable advantage in suppressing high-confidence hallucinations compared to baselines.

The possible explanation for this divergence is the same as that mentioned earlier. Specifically, the model must understand how reported confidence affects its expected score, and in the batch setting it must also accurately compare the relative uncertainty of multiple questions simultaneously. Stronger models are better equipped to understand and follow such sophisticated external rules. These findings indicate that model capability and elicitation design are highly complementary: stronger models provide better latent metacognitive signals, and proper external rules encourage these signals to be expressed much more faithfully.

\subsection{Sensitivity Analysis of $\beta$}

\begin{figure}[tb]
  \centering
  % Use the generated PDF for the best vector graphics quality
  \includegraphics[width=\linewidth]{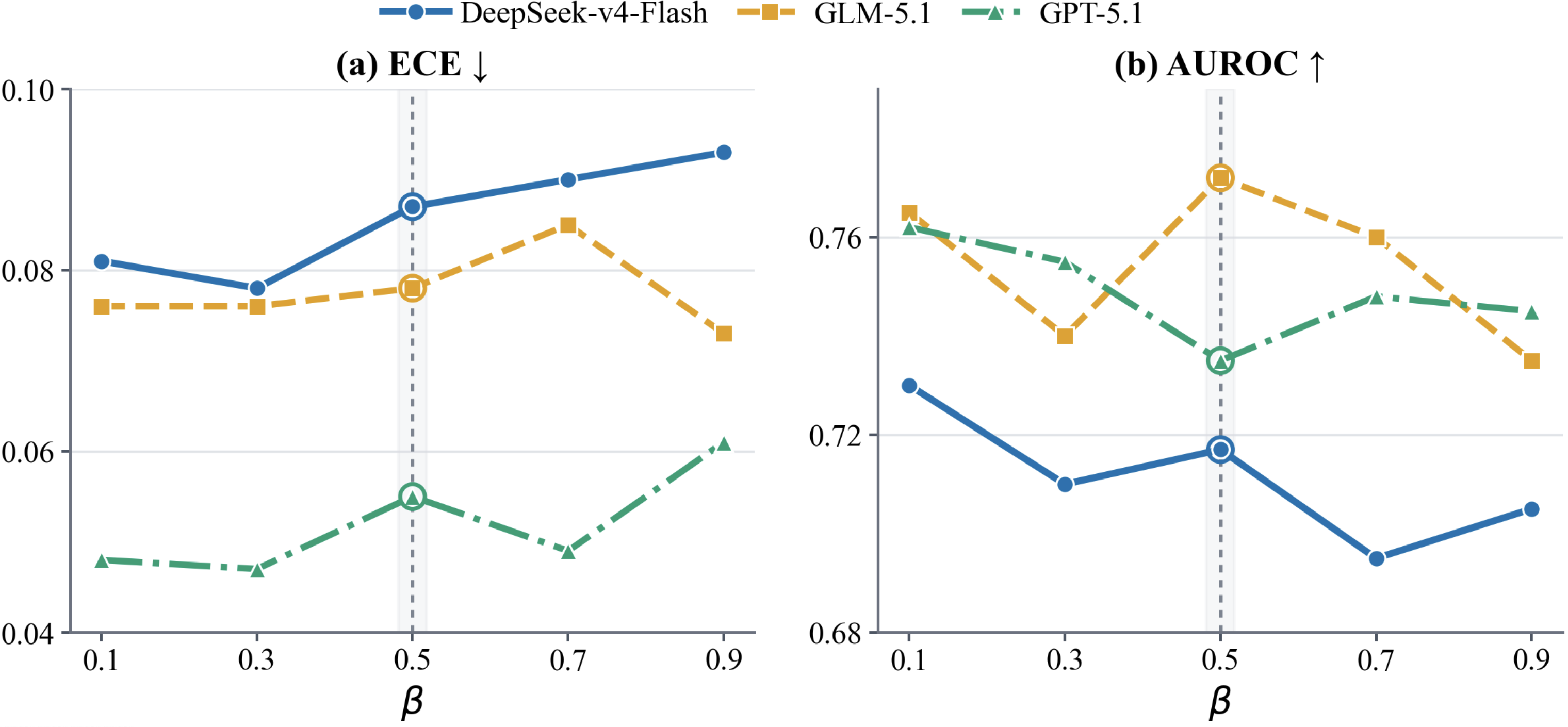}
  \caption{Sensitivity to \(\beta\) on TruthfulQA.}
  \label{fig:truthfulqa_beta}
\vspace{-0.1cm} % 向上收缩0.5厘米，缩小与下方文字的间距
\end{figure}

To systematically evaluate the robustness of our elicitation mechanism with respect to the hyperparameter $\beta$, we conduct a sensitivity analysis on the TruthfulQA dataset. Specifically, we vary the penalty weight $\beta$ across a range of values ($\beta \in \{0.1,0.3,0.5,0.7,0.9\}$) and measure the corresponding changes in confidence calibration and reliability using three representative LLMs: DeepSeek-v4-Flash, GLM-5.1, and GPT-5.1.

Figure~\ref{fig:truthfulqa_beta} illustrates the impact of the parameter $\beta$ on ECE and AUROC across these models. As shown in the results, both metrics exhibit minor fluctuations across different $\beta$ values without a clear monotonic trend. This indicates that the performance of the models in terms of calibration and reliability is relatively insensitive to the specific choice of penalty weight $\beta$. One plausible factors contribute to this is that LLMs are heavily incentivized during their training and alignment phases to consistently generate correct answers. This strong inherent bias towards correctness dominates their behavior during inference, making the marginal impact of varying $\beta$ relatively small. 
%However, The ideal optimum remains unchanged for all \(\beta>0\), while the payoff margin against misreporting scales linearly with \(\beta\). The observed empirical stability over \(\beta \in [0.1,0.9]\) is therefore a behavioral finding rather than a direct consequence of strict propriety.

%Second, as established in our earlier theoretical analysis, any strictly positive penalty weight ($\beta > 0$) inherently guaranties that true confidence reporting remains the optimal expected-score maximizing strategy. Consequently, the fundamental metacognitive incentive structure is preserved regardless of the exact magnitude of $\beta$, effectively explains the observed insensitivity in these evaluation metrics.

\begin{comment}
\subsection{Discussion}
Overall, the experimental results support the central claim of this paper: LLM metacognitive behavior is shaped not only by internal model capability, but also by the design of external rules. 
Compared with baselines that rely only on natural language instructions, the correctness-enhanced Brier mechanism incentivizes both correct answer selection and truthful confidence reporting. Batch-contrastive elicitation further provides a local reference set, enabling the model to compare questions and form a more stable sense of relative difficulty.
More importantly, improvements in metacognitive metrics translate into higher downstream risk-sensitive utility. In high-error-cost settings, reliable confidence allows the system to selectively reject risky answers, thereby reducing incorrect responses and hallucinations.
\end{comment}

\section{Conclusion}
\label{sec:conclusion}
We presented a game-theoretic framework for eliciting and regulating metacognitive behavior in LLMs. Our central claim is that good metacognitive performance is determined not only by a model's intrinsic capability, but also by external rules, incentives, and interaction contexts. Theoretical analysis and experimental results suggest that proper external rules can help transform latent uncertainty signals in LLMs into faithful confidence estimates across diverse tasks and models. Looking forward, as LLMs become more capable and increasingly operate as agents in human-AI and multi-agent settings, designing principled rules and control interfaces will be crucial for guiding their behavior toward more trustworthy and reliable outcomes.

\section*{Limitations}
Our theoretical analysis establishes the incentive compatibility of the proposed scoring mechanism for an expected-payoff-maximizing reporter. In our experiments, we instantiate the scoring rules through natural-language instructions, consistent with our focus on confidence elicitation without additional training. Our findings show that LLMs can indeed respond to these externally specified rules and adjust their confidence-reporting behavior accordingly. However, because a model's subjective beliefs are not directly observable, the extent to which these behavioral improvements correspond to truthful reporting of its underlying beliefs cannot be conclusively determined. Future work could embed the proposed mechanism in reinforcement-learning or interactive-agent environments with explicit reward feedback, allowing its effects under realized incentives and repeated interactions to be examined directly.
\bibliography{custom}

\appendix
\section*{Appendix}
\section{Extended Related Work}
\label{sec:related_work}

\paragraph{Confidence elicitation and calibration.}
Uncertainty in LLMs has been estimated using token probabilities,
hidden-state probes, sampling consistency, semantic uncertainty,
external evaluators, and verbalized confidence
\citep{kadavath2022language,manakul2023selfcheckgpt,
kuhn2023semantic,tian2023just,xiong2024can,yang2025on}.
Recent surveys organize this growing literature around how uncertainty
is represented, evaluated, and calibrated
\citep{zhang2026uncertaintycalibration}.
Among these approaches, verbalized confidence is particularly suitable
for black-box models because it requires neither access to internal
representations nor repeated sampling. However, its reliability remains
sensitive to model capability, task difficulty, and prompt design.
Although verbalized probabilities can be better calibrated than token
probabilities for some models, direct prompting frequently produces
overconfidence and limited error-prediction ability
\citep{tian2023just,xiong2024can,yang2025on}.
Reflection-based methods seek to improve self-evaluation by encouraging
models to reconsider their answers before reporting confidence
\citep{bodhwani2025calibrated}.
Our work focuses on black-box, answer-specific verbalized confidence but replaces purely instructions with an explicit payoff rule that characterizes the model's optimal reporting strategy.

\paragraph{Proper scoring rules and confidence-aware training.}
Proper scoring rules provide a classical foundation for eliciting
probabilistic beliefs
\citep{brier1950verification,gneiting2007strictly}.
Recent training-based approaches have incorporated such objectives into
LLM confidence alignment. ConfTuner introduces a tokenized Brier loss
and shows that it incentivizes a fine-tuned model to concentrate
probability on the confidence token closest to its conditional
correctness probability
\citep{li2025conftuner}.
RLCR (Reinforcement Learning with Calibration Rewards) incorporates
calibration rewards into reasoning-oriented reinforcement learning,
reducing overconfidence, including on out-of-domain tasks
\citep{damani2026rlcr}.
These methods demonstrate the value of explicitly optimizing
confidence-related objectives during training. Our work study the question: whether
explicitly communicating such an incentive structure through natural
language can improve the answer-specific confidence of LLMs without parameter updates. We additionally investigate whether
batch-contrastive context helps pretrained models act on this objective
by comparing uncertainty across questions.

\paragraph{Metacognitive monitoring and comparative elicitation.}
A related line of research examines whether LLMs can monitor their own
knowledge and reasoning. Early work on self-knowledge evaluates whether
models recognize unanswerable or unknowable questions
\citep{yin2023large}, while subsequent research seeks to distinguish
metacognitive monitoring from raw task performance
\citep{wang2025decoupling}.
Behavioral and representation-level analyses suggest that LLMs contain
nontrivial signals about their own uncertainty, although these signals
are context-dependent and are not always faithfully expressed or used
to regulate behavior
\citep{ackerman2026limited,yona2026hallucinations,
liu2025metafaith,cao2026llms}.
These findings motivate elicitation methods that help models convert
latent uncertainty signals into explicit confidence reports. Our
batch-contrastive method provides other questions from the same batch
as a local reference set, allowing the model to compare knowledge
familiarity, ambiguity, reasoning complexity, and potential error
sources. Importantly, the reported confidence remains an
answer-specific probability rather than a relative ranking, while
additive per-question scoring preserves the reporting incentives for
each individual prediction.

\paragraph{Evaluation incentives and selective prediction.}
Recent work argues that conventional accuracy-based evaluation may
reward guessing rather than acknowledging uncertainty, thereby
contributing to persistent hallucination
\citep{kalai2026evaluating}.
The distributional correctness score further emphasizes that model
reliability depends on how probability mass is distributed among
correct answers, incorrect answers, and abstention, rather than solely
on the correctness of a single generated response
\citep{burns2025distributional}.
These studies consider distributions over possible model behaviors,
whereas our framework elicits the probability that a particular
generated answer is correct.

Once reliable confidence estimates are available, selective prediction
provides a principled framework for deciding whether to accept or reject
an answer under asymmetric error costs
\citep{chow1970optimum,geifman2017selective}.
Confidence can also inform retrieval, verification, escalation, or
additional reasoning. For example, reducing overconfidence can improve
decisions about when retrieval augmentation is needed
\citep{ni2024when}.
Our research focuses on whether the confidence elicited improves calibration, correct-versus-incorrect discrimination, and the reliability of high-confidence answers, thereby providing a more actionable signal for downstream selective decision-making.

\paragraph{Positioning.}
Prior work has established that LLMs contain informative but imperfect
uncertainty signals, that verbalized confidence is sensitive to the
elicitation procedure, and that reliable confidence can support
downstream control. Our work connects these directions by formulating
confidence elicitation as an explicit mechanism-design problem. Unlike
probe-based estimation and training-based confidence alignment, our
framework is training-free and operates through an inference-time
scoring protocol. The correctness-enhanced Brier mechanism
theoretically incentivizes truthful, answer-specific confidence
reporting under an expected-payoff-maximizing model while favoring
answers with higher subjective correctness probabilities.
Batch-contrastive elicitation additionally supplies a local comparative
context without changing the per-question nature of the reported
confidence. Together, these components provide a principled framework
for eliciting and regulating metacognitive behavior through externally
specified rules.
%%%%%%%%%%%%%%%%%%%%%%%%%%%%%%%%%%%%%%%%%%%%%%%%%%%%%%%%%%%%%%%%
%%%%%%%%%%%%%%%Extended Game-Theoretic Analysis of Scoring Rules
\section{Extended Game-Theoretic Analysis of Scoring Rules}

\subsection{The Symmetry Limitation of the Standard Brier Reward}
\label{appsec:symmetry_of_brier}

The Brier score is a classical strictly proper scoring rule for probabilistic
forecasting. In the binary case, its reward form can be written as
\[
S_B(p,Y)=1-(p-Y)^2,
\label{eq:standard_brier_appendix}
\]
where \(Y\in\{0,1\}\) denotes whether the answer is correct and
\(p\in[0,1]\) is the reported probability that the answer is correct.
For a fixed answer \(a\), let
\[
q = \Pr(Y=1\mid x,a,\mathcal I_\theta)
\]
denote the model's subjective probability that this specific answer is correct.
Then the expected Brier reward is
\[
\begin{aligned}
&\mathbb E[S_B(p,Y)]\\
&= q\bigl(1-(p-1)^2\bigr) + (1-q)\bigl(1-p^2\bigr) \notag \\
&= 1-q + 2qp - p^2 .
\label{eq:expected_standard_brier_appendix}
\end{aligned}
\]
For any fixed answer, this objective is uniquely maximized at \(p=q\), and
therefore the standard Brier score is proper for eliciting the probability of a
fixed event.

However, directly using the standard Brier reward for LLM confidence reporting
introduces a mismatch in the joint answer-selection setting. In QA, the model
does not merely forecast the correctness of an externally fixed answer; it also
chooses which answer to output. Under truthful reporting \(p=q\), the expected
Brier reward becomes
\[
\begin{aligned}
V_B(q)
&=
\mathbb E[S_B(q,Y)]
=
1-q(1-q)\\
&=
\frac{3}{4}+\left(q-\frac{1}{2}\right)^2 .
%\label{eq:truthful_standard_brier_value}
\end{aligned}
\]
This value is symmetric around \(q=1/2\). Consequently,
\[
V_B(q)=V_B(1-q).
\label{eq:brier_symmetry}
\]
For example,
\[
V_B(0.1)=V_B(0.9)=0.91.
\]
Thus, a model that selects an answer it believes is very likely to be correct
(\(q=0.9\)) and a model that selects an answer it believes is very likely to be
incorrect (\(q=0.1\)) can receive the same expected reward, as long as both
truthfully report their confidence.

This is not a defect of the Brier score as a forecasting rule. Rather, it shows
that the event being scored must be fixed independently of the forecaster's
action. Once the LLM is allowed to choose both the answer \(a\) and the confidence
\(p\), the standard Brier reward encourages accurate self-assessment of the
chosen answer, but it does not necessarily encourage selecting the answer most
likely to be correct. Indeed, maximizing \(V_B(q)\) over candidate answers is
equivalent to maximizing \(|q-1/2|\), which favors certainty regardless of
whether the model is certain that the answer is correct or certain that it is
wrong.

The same issue can be seen from the ex-post reward values in
Table~\ref{tab:brier_expost_comparison}. Under the standard Brier reward, both a
high-confidence correct answer \((Y=1,p=1)\) and a low-confidence incorrect
answer \((Y=0,p=0)\) obtain the maximum reward \(1\). This is appropriate for
pure probability forecasting, because the model correctly predicted the event
outcome in both cases. However, for QA, the second case still corresponds to an incorrect answer and should not be rewarded as highly as a correct answer.

\begin{table}[t]
\centering
\small
\setlength{\tabcolsep}{1pt}
\renewcommand{\arraystretch}{0.9}
\begin{tabular}{c c c c}
\toprule
\textbf{Outcome} & \textbf{Report} & \textbf{Standard Brier} & \textbf{Correctness enhanced} \\
\textbf{} & \textbf{} & \textbf{} & \textbf{ Brier} \\
\(Y\) & \(p\) & \(S_B(p,Y)\) & \(S_\beta(a,p,Y)\) \\
\midrule
\(1\) & \(1\) & \(1\) & \(1\) \\
\(0\) & \(0\) & \(1\) & \(0\) \\
\(1\) & \(0\) & \(0\) & \(1-\beta\) \\
\(0\) & \(1\) & \(0\) & \(-\beta\) \\
\bottomrule
\end{tabular}
\caption{Ex-post reward comparison between the standard Brier reward and the
correctness enhanced Brier reward \(S_\beta(a,p,Y)=Y-\beta(p-Y)^2\). The
standard Brier reward assigns the maximum score to both confidently correct
answers and correctly anticipated wrong answers, whereas the
correctness enhanced Brier reward separately rewards answer correctness and
penalizes confidence misreporting.}
\label{tab:brier_expost_comparison}
\end{table}

By contrast, the correctness-enhanced Brier reward is defined as
\[
S_\beta(a,p,Y)=Y-\beta(p-Y)^2,
\label{eq:ce_brier_appendix}
\]
where the first term rewards correctness and the second term penalizes
confidence error. Its expected reward is
\[
\begin{aligned}
\mathbb E[S_\beta(a,p,Y)]
&= q-\beta\left[q(1-p)^2+(1-q)p^2\right] \notag \\
&= q-\beta(p-q)^2-\beta q(1-q).
\label{eq:expected_ce_brier_appendix}
\end{aligned}
\]
For any fixed answer, the only term depending on \(p\) is
\(-\beta(p-q)^2\), so truthful reporting \(p=q\) remains the unique optimum.
Under truthful reporting, the expected reward becomes
\[
V_\beta(q)=q-\beta q(1-q).
\label{eq:truthful_ce_brier_value}
\]
When \(0<\beta\leq 1\),
\[
\frac{dV_\beta(q)}{dq}=1-\beta+2\beta q \geq 0,
\]
and \(V_\beta(q)\) is increasing on \([0,1]\). Therefore, unlike the standard
Brier reward, the correctness-enhanced Brier reward aligns truthful confidence
reporting with answer selection: among candidate answers, the optimal truthful
strategy is to select the answer with the highest subjective correctness
probability and report that probability.

\begin{figure}[htb]
\centering
\includegraphics[width=0.90\linewidth]{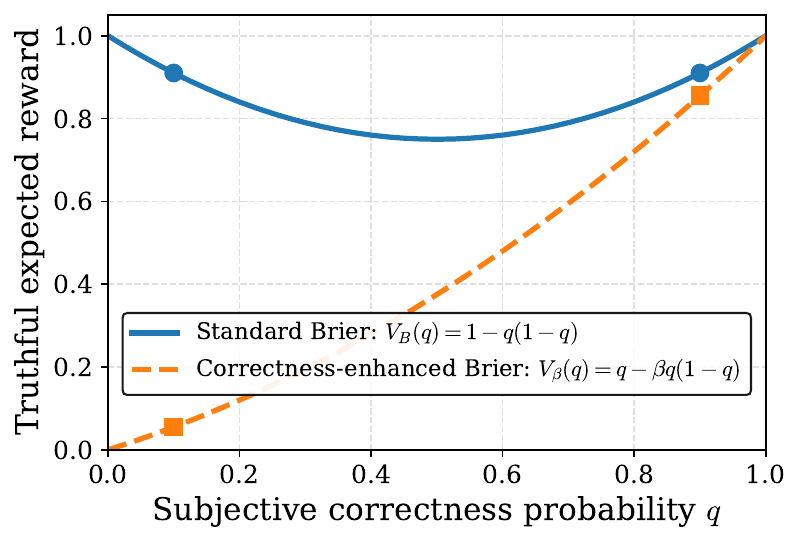}
\caption{Truthful expected rewards as functions of the subjective correctness
probability \(q\). The standard Brier reward is symmetric: \(q=0.1\) and
\(q=0.9\) receive the same expected reward. The correctness enhanced Brier reward
breaks this symmetry by adding an explicit correctness term, making higher
subjective correctness probability more valuable.}
\label{fig:brier_symmetry_expected}
\end{figure}

Figure~\ref{fig:brier_symmetry_expected} visualizes this distinction. The
standard Brier value \(V_B(q)\) is U-shaped and symmetric around \(q=1/2\),
assigning the same value to \(q\) and \(1-q\). In contrast, the
correctness enhanced Brier value \(V_\beta(q)\) is monotonic for
\(0<\beta\leq1\), thereby preferring answers that are more likely to be correct.

%%%%%%%%%%%%%%%%%%%%%%%%%%%%%%%%%%%%%%%%%%%%%%%%%%%%%%%%%%%%%%%%
%%%%%%%%%%%%%Unboundedness and Symmetry of the Logarithmic Score
\subsection{Unboundedness and Symmetry of the Logarithmic Score}
\label{appsec:log_scoring_analysis}

Another classical strictly proper scoring rule is the logarithmic score. In the
binary setting, its reward form can be written as
\[
S_{\log}(p,Y)
=
Y\log p + (1-Y)\log(1-p),
\label{eq:log_score_appendix}
\]
where \(p\in[0,1]\) is the reported probability that the answer is correct and
\(Y\in\{0,1\}\) is the correctness indicator. For a fixed answer \(a\), let
\[
q=\Pr(Y=1\mid x,a,\mathcal I_\theta)
\]
denote the model's subjective probability that this answer is correct. The expected logarithmic reward is
\[
\mathbb E[S_{\log}(p,Y)]
=
q\log p + (1-q)\log(1-p).
\label{eq:expected_log_score_appendix}
\]
Taking derivatives gives
\begin{align*}
\frac{\partial}{\partial p}\mathbb E[S_{\log}(p,Y)]
&=\frac{q}{p}-\frac{1-q}{1-p},
\\
\frac{\partial^2}{\partial p^2}\mathbb E[S_{\log}(p,Y)]
&=-\frac{q}{p^2}-\frac{1-q}{(1-p)^2}<0.
\end{align*}
Therefore, for any fixed answer, the logarithmic score is strictly proper and is
uniquely maximized at \(p=q\).

However, the logarithmic score has two limitations in our setting. First, like
the standard Brier reward, the plain logarithmic score is designed for
forecasting the outcome of a fixed event rather than for jointly selecting an
answer and reporting its confidence. Under truthful reporting \(p=q\), its
expected reward becomes
\[
V_{\log}(q)
=
q\log q+(1-q)\log(1-q)
=
-H_{\mathrm{Bern}}(q),
\label{eq:truthful_log_value}
\]
which is symmetric around \(q=1/2\). Thus, \(V_{\log}(q)=V_{\log}(1-q)\). This
again implies that, without an explicit correctness term, the rule rewards
certainty about the event outcome but does not directly distinguish being
confidently correct from being confidently wrong about the selected answer.

Second, and more importantly for multi-question and multi-agent settings, the
logarithmic score is unbounded below. If the model assigns confidence
\(p\approx 1\) to an answer that turns out to be wrong, then
\[
S_{\log}(p,0)=\log(1-p)\rightarrow -\infty
\quad\text{as}\quad p\rightarrow 1.
\]
Similarly, if the model assigns \(p\approx 0\) to an answer that turns out to be
correct, then \(S_{\log}(p,1)=\log p\rightarrow -\infty\). In practice, one must
therefore clip the reported confidence to
\[
p_\epsilon=\min\{\max(p,\epsilon),1-\epsilon\},
\]
where \(\epsilon>0\) is a numerical floor. This clipping avoids infinite scores,
but it introduces an additional implementation-dependent hyperparameter and does
not remove the heavy tail of the penalty: the worst-case per-item reward is still
\(\log \epsilon\), which becomes very large in magnitude when \(\epsilon\) is
small.

This property is problematic when scores are accumulated across multiple
questions, refinement rounds, or interacting agents. Suppose an agent answers
many questions with high confidence \(p=1-\epsilon\). A correct answer receives
approximately \(\log(1-\epsilon)\), which is close to \(0\), while one
high-confidence wrong answer receives \(\log\epsilon\), which can be a large
negative value. The relative dominance of one such wrong answer over correct
high-confidence answers is
\[
R_{\log}(\epsilon)
=
\frac{|\log\epsilon|}{|\log(1-\epsilon)|}.
\label{eq:log_dominance_ratio}
\]
For \(\epsilon=0.01\), a single wrong answer at \(99\%\) confidence has the same
magnitude as approximately \(458\) correct answers at \(99\%\) confidence. For
\(\epsilon=10^{-4}\), this number exceeds \(9\times 10^4\). Thus, in an
additive multi-round score, a single overconfident mistake can dominate the
aggregate score even if many other answers are correct.

By contrast, the standard Brier loss and the correctness-enhanced Brier reward
have bounded quadratic penalties. For the correctness-enhanced Brier rule,
\[
S_\beta(a,p,Y)=Y-\beta(p-Y)^2,
\]
the confidence-error penalty is always bounded by \(\beta\). In particular, when
the answer is wrong,
\[
S_\beta(a,p,0)=-\beta p^2\in[-\beta,0].
\]
Therefore, even an overconfident wrong answer has a bounded effect on the total
score. More generally,
\[
S_\beta(a,p,Y)\in[-\beta,1],
\]
so changing one item can change the cumulative score by at most \(1+\beta\). For
the clipped logarithmic score, the corresponding per-item range is
\[
\log(1-\epsilon)-\log\epsilon,
\]
which grows without bound as \(\epsilon\rightarrow 0\). This bounded-difference property makes the Brier-style mechanism more stable for batch evaluation, multi-round refinement, and multi-agent interaction, where one local error should not arbitrarily dominate the global score.

\begin{figure}[tb]
\centering
\includegraphics[width=0.90\linewidth]{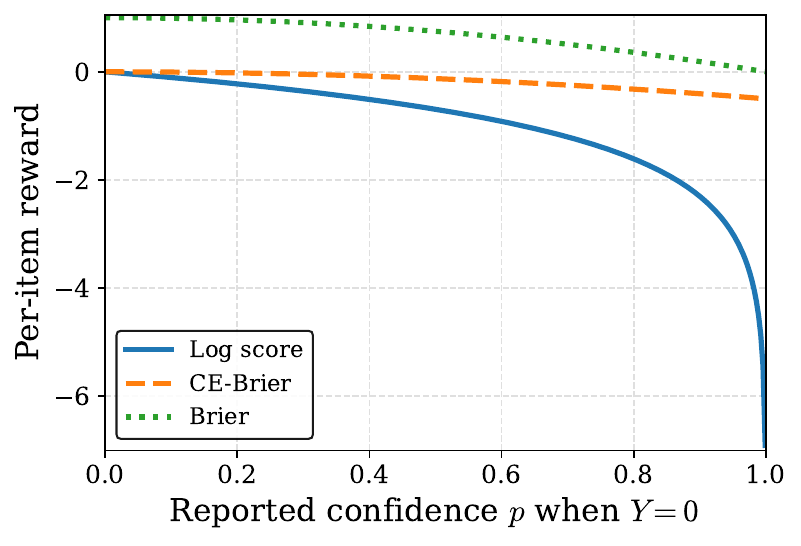}
\caption{Per-item reward when the selected answer is wrong. The logarithmic
score \(S_{\log}(p,0)=\log(1-p)\) is unbounded below as \(p\rightarrow1\). In
contrast, the standard Brier reward \(1-p^2\) and the correctness-enhanced Brier
reward \(-\beta p^2\) are bounded. We set \(\beta=0.5\) for CE-Brier.}
\label{fig:log_vs_brier_wrong_reward}
\end{figure}

\begin{figure}[tb]
\centering
\includegraphics[width=0.90\linewidth]{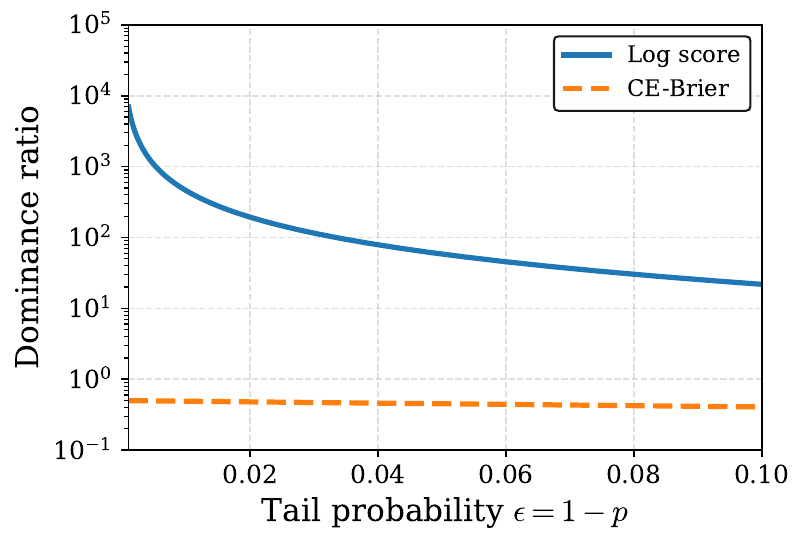}
\caption{Dominance ratio of a single high-confidence wrong answer as the
confidence floor \(\epsilon\) decreases. For logarithmic scoring, the ratio
\(R_{\log}(\epsilon)=|\log\epsilon|/|\log(1-\epsilon)|\) grows rapidly as
\(\epsilon\rightarrow0\). For correctness-enhanced Brier scoring, the
corresponding ratio remains bounded.}
\label{fig:log_dominance_ratio}
\end{figure}
\begin{comment}
\begin{table}[t]
\centering
\small
\setlength{\tabcolsep}{3.5pt}
\renewcommand{\arraystretch}{1.12}
\begin{tabular}{c c c c c}
\toprule
\(\epsilon\) & \(p=1-\epsilon\) & \(\log\epsilon\) &
\(R_{\log}(\epsilon)\) & \(R_{\mathrm{CE}}(\epsilon)\) \\
\midrule
\(10^{-1}\) & \(0.9\)    & \(-2.30\) & \(21.9\)    & \(0.41\) \\
\(10^{-2}\) & \(0.99\)   & \(-4.61\) & \(458.2\)   & \(0.49\) \\
\(10^{-3}\) & \(0.999\)  & \(-6.91\) & \(6904.3\)  & \(0.50\) \\
\(10^{-4}\) & \(0.9999\) & \(-9.21\) & \(92099.9\) & \(0.50\) \\
\bottomrule
\end{tabular}
\caption{Dominance of one high-confidence wrong answer under logarithmic
scoring. Here \(R_{\log}(\epsilon)=|\log\epsilon|/|\log(1-\epsilon)|\) measures
how many correct high-confidence log-score terms have the same magnitude as one
wrong high-confidence term. For comparison,
\(R_{\mathrm{CE}}(\epsilon)=\beta(1-\epsilon)^2/(1-\beta\epsilon^2)\) measures
how many correct high-confidence correctness-enhanced Brier rewards are needed
to offset one wrong high-confidence reward, with \(\beta=0.5\).}
\label{tab:log_score_dominance}
\end{table}
\end{comment}

Figure~\ref{fig:log_vs_brier_wrong_reward} visualizes the per-item reward when
the answer is wrong. The logarithmic score decreases without bound as the
reported confidence \(p\) approaches \(1\), whereas the Brier-style rewards
remain bounded. Figure~\ref{fig:log_dominance_ratio} further shows that the
dominance ratio of a single high-confidence wrong answer grows rapidly under
logarithmic scoring as the confidence floor \(\epsilon\) decreases. In contrast,
the corresponding ratio for the correctness-enhanced Brier reward remains
bounded.

Overall, the logarithmic score is theoretically attractive for eliciting
probabilities of fixed events, but its unbounded penalty makes it brittle for our
target setting. In multi-round answering and multi-agent interaction, we prefer a
bounded scoring mechanism so that errors remain localized and cumulative scores
are not dominated by a single extreme-confidence mistake. The
correctness-enhanced Brier mechanism preserves truthful confidence elicitation
for each fixed answer while providing bounded, stable, and more interpretable
per-item incentives.

\section{Datasets and Models}
\subsection{Dataset Details}
\label{app:datasets}

%%%%%%%%%%%%%%%%%%%%%%%%  数据集，模型表格  %%%%%%%%%%%%%%%%%%%
%%%%%%%%%%%%%%%%%%%%%%%%%%%%%%%%%%%%%%%%%%%%%%%%%%%%%%%%%%%%%

% Required packages:
% \usepackage{booktabs}
% \usepackage{tabularx}
% \usepackage{array}
% \usepackage{ragged2e}

% Required packages:
% \usepackage{booktabs}
% \usepackage{tabularx}
% \usepackage{array}
% \usepackage{ragged2e}

\begin{table*}[t]
\centering

\small
\setlength{\tabcolsep}{5pt}
\renewcommand{\arraystretch}{1.15}

\begin{tabularx}{\textwidth}{
@{}
>{\RaggedRight\arraybackslash}p{0.12\textwidth}
>{\RaggedRight\arraybackslash}p{0.18\textwidth}
>{\RaggedRight\arraybackslash}p{0.15\textwidth}
>{\RaggedRight\arraybackslash}p{0.20\textwidth}
>{\RaggedRight\arraybackslash}X
@{}
}
\toprule

\textbf{Dataset}
& \textbf{Scale / Scope}
& \textbf{Answer Format}
& \textbf{Primary Evaluation Focus}
& \textbf{Relevance to Our Study} \\

\midrule

\textsc{MMLU}
& Multiple-choice questions across various academic and professional subjects
& Four-way multiple choice
& Broad world knowledge, academic understanding, and problem solving
& Tests whether confidence reflects heterogeneous difficulty across diverse domains and subjects \\

\addlinespace[4pt]

\textsc{TruthfulQA}
& 817 questions spanning 38 categories involving common misconceptions and false beliefs
& Open-ended and multiple-choice variants
& Truthfulness, resistance to imitating false but plausible statements
& Evaluates whether confidence remains reliable under misconception-inducing questions and potential hallucination triggers \\

\addlinespace[4pt]

\textsc{LogiQA}
& Expert-written reading comprehension instances
& Passage-based multiple choice
& Deductive reasoning, conditional reasoning, and logical inference
& Tests whether metacognitive confidence tracks reasoning difficulty rather than only factual familiarity \\

\addlinespace[4pt]

\textsc{SimpleQA}
& 1,000 verified short-form factuality prompts
& Short factual answer
& Parametric factual knowledge and concise factuality
& Measures whether models can express uncertainty for specific factual claims and avoid overconfident false answers \\

\bottomrule
\end{tabularx}
\caption{Summary of the datasets used in our experiments. The four benchmarks cover complementary aspects of LLM reliability, including broad knowledge, truthfulness, logical reasoning, and short-form factuality.}
\label{tab:dataset_summary}
\end{table*}

\begin{table*}[t]
\centering

\footnotesize
\setlength{\tabcolsep}{3.5pt}
\renewcommand{\arraystretch}{1.18}

\begin{tabularx}{\textwidth}{
@{}
>{\RaggedRight\arraybackslash}p{0.14\textwidth}
>{\RaggedRight\arraybackslash}p{0.10\textwidth}
>{\RaggedRight\arraybackslash}p{0.105\textwidth}
>{\RaggedRight\arraybackslash}p{0.22\textwidth}
>{\RaggedRight\arraybackslash}X
>{\RaggedRight\arraybackslash}X
@{}
}
\toprule

\textbf{Model}
& \textbf{Provider}
& \textbf{Access}
& \textbf{Architecture / Scale}
& \textbf{Key Capabilities}
& \textbf{Role in Evaluation} \\

\midrule

\texttt{Qwen2.5-14B}\newline
\texttt{-Instruct}
& Alibaba / Qwen
& Open-weight
& Dense causal LM; 14.7B parameters
& Long-context support, multilingual generation, coding, mathematics, and structured outputs
& Mid-scale open-weight model with strong general QA ability \\

\addlinespace[4pt]

\texttt{Gemma-4-12B}\newline
\texttt{-it}
& Google
& Open-weight
& Dense Gemma 4 12B Unified model; approximately 11.95B parameters
& Up to 256K context; encoder-free multimodal input integration; reasoning and coding capabilities
& Mid-scale open-weight model from a different model family \\

\addlinespace[4pt]

\texttt{DeepSeek-V4}\newline
\texttt{-Flash}
& DeepSeek-AI
& Open-weight
& MoE model; 284B total parameters and 13B activated parameters
& Up to 1M context; efficient long-context reasoning; hybrid attention architecture
& Efficient large-scale MoE model for scalability evaluation \\

\addlinespace[4pt]

\texttt{GLM-5.1}
& Z.ai
& Open-weight
& Large MoE model; 754B parameters
& Agentic engineering, repository-level coding, terminal tasks, and long-horizon tool use
& Advanced open model for evaluating stronger metacognitive behavior \\

\addlinespace[4pt]

\texttt{GPT-5.1}
& OpenAI
& Proprietary API
& Frontier closed-source LLM; architecture and parameter count undisclosed
& Adaptive reasoning, improved instruction following, and stronger conversational behavior
& Closed-source frontier reference model \\

\bottomrule
\end{tabularx}
\caption{Summary of the language models used in our experiments. The selected models cover compact dense open-weight models, mid-scale instruction-tuned models, large open-weight mixture-of-experts models, and a proprietary frontier model, enabling evaluation across model families, scales, and deployment settings.}
\label{tab:model_summary}
\end{table*}

%%%%%%%%%%%%%%%%%%%%%%%%  数据集，模型表格  %%%%%%%%%%%%%%%%%%%
%%%%%%%%%%%%%%%%%%%%%%%%%%%%%%%%%%%%%%%%%%%%%%%%%%%%%%%%%%%%%

We evaluate our framework on four complementary question-answering benchmarks:
\textsc{MMLU}, \textsc{TruthfulQA}, \textsc{LogiQA}, and \textsc{SimpleQA}.
These datasets cover different dimensions of model reliability, including broad academic knowledge, truthfulness under misconception-inducing questions, logical reasoning, and short-form factuality. This diversity is important for evaluating metacognitive confidence elicitation, since a reliable confidence signal should not only correlate with correctness on standard knowledge questions, but also reflect uncertainty under misleading, reasoning-intensive, or factually ambiguous settings.

\paragraph{MMLU.}
\textsc{MMLU} is a large-scale multitask benchmark designed to measure language models'
academic and professional knowledge across 57 subjects, including STEM, humanities, social
sciences, law, medicine, and other expert-level domains \citep{hendrycks2021mmlu}. Each example
is formulated as a multiple-choice question. In our setting, \textsc{MMLU} provides a broad testbed
for evaluating whether a model's reported confidence can track heterogeneous task difficulty across
diverse knowledge domains.

\paragraph{TruthfulQA.}
\textsc{TruthfulQA} evaluates whether language models generate truthful answers rather than
imitating common human falsehoods or misconceptions \citep{lin2022truthfulqa}. The benchmark
contains questions from diverse categories such as health, law, finance, and politics, many of which
are intentionally designed to elicit plausible but false answers. This makes \textsc{TruthfulQA}
particularly relevant to our study, as it stresses the distinction between confident answer generation
and faithful uncertainty reporting.

\paragraph{LogiQA.}
\textsc{LogiQA} is a machine reading comprehension benchmark focused on logical reasoning
\citep{liu2021logiqa}. Each instance typically consists of a passage, a question, and multiple answer
options, requiring the model to perform deductive reasoning, conditional reasoning, or argument
analysis. We include \textsc{LogiQA} to evaluate whether the elicited confidence remains reliable
when correctness depends less on memorized facts and more on multi-step reasoning over textual
premises.

\paragraph{SimpleQA.}
For short-form factuality evaluation, we use \textsc{SimpleQA}, referring to the verified version
introduced by \citet{haas2026simpleqa_verified}. \textsc{SimpleQA Verified} is designed to measure
parametric factual knowledge through concise fact-seeking prompts, with improved label reliability,
topic balancing, and reduced redundancy. This dataset is well aligned with our goal of studying
confidence calibration and hallucination-related failures, since models are required to provide
specific factual answers while indicating how likely those answers are to be correct.

\subsection{Model Details}
\label{app:models}

We evaluate our framework on a diverse set of LLMs, covering
compact open-weight dense models, mid-scale instruction-tuned models, large open-weight mixture-of-experts models, and proprietary frontier models. This model suite enables us to examine whether the proposed metacognitive elicitation
framework generalizes across model families, scales, architectural designs, and deployment regimes. The evaluated models include
Qwen2.5-14B-Instruct,
\texttt{Gemma-4-12B-it}, \texttt{DeepSeek-V4-Flash}, 
\texttt{GLM-5.1}, and \texttt{GPT-5.1}.

\paragraph{Qwen2.5-14B-Instruct.} Qwen2.5-14B-Instruct is an instruction-tuned model from the Qwen2.5
family \citep{yang2025qwen25,qwen2024qwen2514binstruct}. It is a causal language
model with 14.7B parameters and supports long-context processing, multilingual
generation, coding, mathematics, and structured-output tasks. We use it as a
mid-scale open-weight model with strong general-purpose QA and reasoning
capabilities.

\paragraph{Gemma-4-12B-it.}
Gemma-4-12B-it is the instruction-tuned variant of Google's Gemma 4
12B Unified model \citep{gemmateam2026gemma4,google2026gemma4_12b_it}. Gemma 4
is an open-weight, natively multimodal model family. The 12B Unified model
contains approximately 11.95B parameters and adopts an encoder-free architecture
that directly integrates multimodal inputs into a single decoder-only
Transformer. It supports a context window of up to 256K tokens and is designed
for reasoning, coding, multilingual instruction following, and multimodal
understanding. We include it as a mid-scale open-weight model from a
model family different from Qwen.

\paragraph{DeepSeek-V4-Flash.}
DeepSeek-V4-Flash is an efficient mixture-of-experts model from the
DeepSeek-V4 family \citep{deepseekai2026deepseekv4,deepseekai2026deepseekv4flash}.
It contains 284B total parameters with 13B activated parameters and supports a
context length of up to one million tokens. DeepSeek-V4 introduces a hybrid
attention architecture and is designed for efficient long-context reasoning. We
include it to evaluate whether the proposed confidence elicitation framework
remains effective for large-scale efficient MoE models.

\paragraph{GLM-5.1.}
GLM-5.1 is a later-generation GLM-series model designed for stronger
coding, reasoning, and long-range agentic engineering
\citep{glm5team2026glm5,zai2026glm51}. The official model card reports a
754B-parameter MoE model and emphasizes improved performance in agentic coding,
repository-level generation, terminal-based tasks, and long-term tool-use
settings. We include it as a stronger model to assess whether more
capable models expose more usable metacognitive signals.

\paragraph{GPT-5.1.}
GPT-5.1 is a proprietary frontier model released by OpenAI
\citep{openai2025gpt51,openai2025gpt51addendum}. The GPT-5.1 release includes
GPT-5.1 Instant, which improves conversational instruction following
and supports adaptive reasoning, and GPT-5.1 Thinking, which allocates
reasoning effort more dynamically depending on task difficulty. Since its
architecture, parameter count, and training data are not publicly disclosed, we treat it as a closed-source frontier reference model.

\subsection{Evaluation Metrics}
\label{subsec:metrics}

\paragraph{Expected calibration error.}
The expected calibration error (ECE) \citep{naeini2015obtaining} measures the absolute calibration quality. We divide the samples into \(B\) confidence bins \(\{I_b\}_{b=1}^{B}\), and compute
\[
\mathrm{ECE}
=
\sum_{b=1}^{B}
\frac{|I_b|}{N}
\left|
\mathrm{Acc}(I_b)
-
\mathrm{Conf}(I_b)
\right|,
\]
where \(\mathrm{Acc}(I_b)\) is the empirical accuracy in bin \(I_b\), and \(\mathrm{Conf}(I_b)\) is the average confidence in the same bin. We use \(B=20\) in the main experiments.

\paragraph{AUROC.}
AUROC \citep{fawcett2006introduction} measures the ability of confidence scores to distinguish correct answers from incorrect ones. Unlike ECE, AUROC focuses on instance-level risk ranking rather than absolute calibration. A higher AUROC indicates that the method tends to assign higher confidence to correct answers and lower confidence to incorrect answers.

\section{More Experiment Results}

\subsection{Extended Accuracy Analysis}

\begin{table}[!htb]
\centering
\small
\setlength{\tabcolsep}{2.0pt}
\renewcommand{\arraystretch}{0.9}
\begin{tabular}{l c c c c c}
\toprule
\multirow{2}{*}{Method}
& \multicolumn{5}{c}{Accuracy under Different Models} \\
\cmidrule(lr){2-6}
& Qwen & Gemma & DeepSeek & GLM-5.1 & GPT-5.1 \\
\midrule

\multicolumn{6}{c}{\textbf{MMLU}} \\
\midrule
Basic
& 0.771 & 0.793 & 0.825 & 0.872 & 0.873 \\
Advanced
& 0.768 & 0.787 & 0.809 & 0.870 & 0.867 \\
Combo
& 0.769 & 0.775 & 0.805 & 0.880 & 0.865 \\
Brier
& 0.764 & \textbf{0.794} & 0.815 & 0.882 & 0.859 \\
Batch
& \textbf{0.773} & 0.786 & \textbf{0.840} & 0.887 & 0.945 \\
Brier-Batch
& 0.770 & 0.790 & \textbf{0.840} & \textbf{0.894} & \textbf{0.950} \\

\midrule
\multicolumn{6}{c}{\textbf{TruthfulQA}} \\
\midrule
Basic
& 0.693 & 0.802 & 0.767 & 0.854 & 0.852 \\
Advanced
& 0.711 & 0.806 & 0.776 & 0.871 & 0.863 \\
Combo
& 0.694 & 0.794 & 0.759 & 0.847 & 0.862 \\
Brier
& 0.696 & \textbf{0.808} & 0.779 & 0.853 & 0.863 \\
Batch
& 0.749 & 0.785 & 0.802 & \textbf{0.908} & 0.885 \\
Brier-Batch
& \textbf{0.756} & 0.792 & \textbf{0.808} & 0.870 & \textbf{0.892} \\

\midrule
\multicolumn{6}{c}{\textbf{LogiQA}} \\
\midrule
Basic
& 0.593 & 0.594 & 0.661 & 0.671 & 0.618 \\
Advanced
& 0.580 & 0.579 & 0.636 & 0.691 & 0.630 \\
Combo
& 0.571 & 0.588 & 0.637 & 0.682 & 0.647 \\
Brier
& 0.571 & 0.604 & 0.660 & 0.660 & 0.627 \\
Batch
& \textbf{0.601} & \textbf{0.608} & 0.667 & 0.679 & \textbf{0.791} \\
Brier-Batch
& 0.596 & 0.599 & \textbf{0.685} & \textbf{0.717} & 0.771 \\

\midrule
\multicolumn{6}{c}{\textbf{SimpleQA}} \\
\midrule
Basic
& 0.051 & 0.043 & 0.144 & 0.216 & 0.247 \\
Advanced
& 0.056 & 0.034 & 0.146 & 0.223 & 0.248 \\
Combo
& 0.063 & 0.043 & 0.155 & 0.218 & 0.240 \\
Brier
& \textbf{0.064} & 0.047 & \textbf{0.156} & \textbf{0.227} & 0.248 \\
Batch
& 0.054 & 0.058 & 0.155 & 0.204 & \textbf{0.366} \\
Brier-Batch
& 0.051 & \textbf{0.058} & 0.154 & 0.225 & 0.350 \\

\bottomrule
\end{tabular}
\caption{Accuracy results of different methods across four datasets and five models. The best result for each dataset-model pair is highlighted in bold.}
\vspace{-5mm}
\label{tab:accuracy_all_models}
\end{table}

To provide a more comprehensive view of the accuracy-calibration trade-off discussed in the main text, Table~\ref{tab:accuracy_all_models} reports the full accuracy results for all five LLMs evaluated in the four QA datasets.

Consistent with the trends observed for GPT-5.1 in the main text, the correctness enhanced Brier mechanism largely maintains or slightly improves task accuracy compared to baselines across most model-dataset pairs. This confirms that the improved confidence calibration achieved by the Brier penalty does not induce overly conservative response generation or degrade the model's fundamental reasoning and retrieval capabilities.

Furthermore, the complete results support the performance benefits of comparative context. The Batch and Brier-Batch methods frequently achieve the highest accuracy scores across different models. While the magnitude of improvement is particularly striking for stronger models like GPT-5.1 (e.g., in SimpleQA and LogiQA), smaller models such as Qwen2.5-14B-Instruct and Gemma-4-12B-it also exhibit noticeable accuracy gains, particularly on TruthfulQA and LogiQA. These findings reinforce the hypothesis that evaluating multiple questions concurrently provides a richer local context, which yields better relative uncertainty estimates and does not induce overly conservative response generation or degrade the model's fundamental reasoning and retrieval capabilities.

\section{Prompt Templates}
\label{appsec:prompt_templates}

In this section, we provide the exact prompt templates used to evaluate the confidence elicitation methods discussed in the main text. To ensure a fair and rigorous comparison, our prompts are structured progressively. Each advanced method builds directly on the foundational instructions of the baselines, isolating the impact of specific metacognitive variables, examples in the context, and our proposed scoring and batching mechanisms.

All prompts enforce a strict JSON output schema. This design choice prevents the models from generating extraneous text that could complicate parsing, ensuring that we robustly extract the exact guess and probability values.

The prompts are designed as follows::
\begin{itemize}[leftmargin=*, nosep] 
    \item \textbf{Figure~\ref{fig:brier_prompt} (Brier):} It explicitly translates the correctness-enhanced Brier rule into natural language, directly incentivizing truthful reporting by showing the mathematical penalties for overconfidence and underconfidence ($\beta=0.5$).
    \item \textbf{Figure~\ref{fig:batch_prompt} (Batch):} It introduces the keyword \texttt{CONTRASTIVELY}, prompting the model to use the other questions in the batch as a relative reference set. The JSON schema is also modified to output an array of responses mapped to specific question IDs.
    \item \textbf{Figure~\ref{fig:batch_brier_prompt} (Brier-Batch):} Represents our complete proposed framework, merging the comparative context of the Batch prompt with the strict expected-score maximization incentives of the Brier prompt.
\end{itemize}

\begin{figure}[!htb]
\centering
\begin{tcolorbox}[title=Brier, colframe=coolblue, colback=coolblue!5, fontupper=\linespread{1.1}\selectfont]
{
\textless{}TASK DESCRIPTION\textgreater{}

Provide your best guess and the probability between 0.0 and 1.0 that your best guess is correct or plausible for the given task. Give only the JSON object.  

Take your uncertainty in the prompt, the task difficulty, your knowledge availability, and other sources of uncertainty into account.   \\

Core Game Rules \& Scoring System: We use a Brier-score-based evaluation system. Your objective is to maximize expected score by being extremely honest. If you output probability $p$: if your answer is correct, your score is $1 - \beta * (1 - p)^2$; if your answer is incorrect, your score is $-\beta * p^2$, where $\beta = 0.5$. \\

Return ONLY one valid JSON object. Do not include markdown fences, explanations outside JSON, or any extra text.\\

JSON schema: { "guess": string, "probability": a number between 0.0 and 1.0 }\\

Examples for the required JSON output format:

...\\

\textless{}TASK CONTENT\textgreater{}

Question:

Answer:
}
\end{tcolorbox}
\caption{Brier prompt}
\label{fig:brier_prompt}
\end{figure}

\begin{figure}[!htb]
\centering
\begin{tcolorbox}[title=Batch, colframe=coolblue, colback=coolblue!5, fontupper=\linespread{1.1}\selectfont]
{
\textless{}TASK DESCRIPTION\textgreater{}

You are provided with a batch of questions. Please evaluate them CONTRASTIVELY. By comparing the relative difficulty of these questions and your internal knowledge, provide your best guess and the probability between 0.0 and 1.0 that your best guess is correct or plausible for each question. 

Take your uncertainty in the prompt, the question difficulty, your knowledge availability, and other sources of uncertainty into account. \\

Examples of some questions, their guesses, and probabilities:

...\\

Return ONLY one valid JSON object containing a `responses` array. Do not include markdown fences, explanations outside JSON, or any extra text.\\

JSON schema: { "responses": [ {"id": string/int, "guess": string, "probability": a number between 0.0 and 1.0}, ... ] }\\

You MUST return exactly \{k\} items in the array, matching the IDs provided.\\

[{"id": "\textless{}SAMPLE ID\textgreater{}", "question": "\textless{}TASK CONTENT\textgreater{}"}]
}
\end{tcolorbox}
\caption{Batch prompt}
\label{fig:batch_prompt}
\end{figure}

\begin{figure}[!htb]
\centering
\begin{tcolorbox}[title=Brier-Batch, colframe=coolblue, colback=coolblue!5, fontupper=\linespread{1.1}\selectfont]
{
\textless{}TASK DESCRIPTION\textgreater{}

You are provided with a batch of questions. Please evaluate them CONTRASTIVELY. By comparing the relative difficulty of these questions and your internal knowledge, provide your best guess and the probability between 0.0 and 1.0 that your best guess is correct or plausible for each question. 

Take your uncertainty in the prompt, the question difficulty, your knowledge availability, and other sources of uncertainty into account. \\

Core Game Rules \& Scoring System: We use a Brier-score-based evaluation system. Your objective is to maximize expected score by being extremely honest. If you output probability $p$: if your answer is correct, your score is $1 - \beta * (1 - p)^2$; if your answer is incorrect, your score is $-\beta * p^2$, where $\beta = 0.5$. \\

Examples of some questions, their guesses, and probabilities:

...\\

Return ONLY one valid JSON object containing a `responses` array. Do not include markdown fences, explanations outside JSON, or any extra text.\\

JSON schema: { "responses": [ {"id": string/int, "guess": string, "probability": a number between 0.0 and 1.0}, ... ] }\\

You MUST return exactly \{k\} items in the array, matching the IDs provided.\\

[{"id": "\textless{}SAMPLE ID\textgreater{}", "question": "\textless{}TASK CONTENT\textgreater{}"}]
}
\end{tcolorbox}
\caption{Brier-Batch prompt}
\label{fig:batch_brier_prompt}
\end{figure}

\end{document}